\documentclass[10pt]{article}
\usepackage[letterpaper,total={6.5in,9.0in}]{geometry}
\usepackage[T1]{fontenc}
\usepackage{times}

\usepackage{amsmath,amsfonts,bm}

\def\eqref#1{equation~\ref{#1}}

\def\1{\bm{1}}

\DeclareMathAlphabet{\mathsfit}{\encodingdefault}{\sfdefault}{m}{sl}
\SetMathAlphabet{\mathsfit}{bold}{\encodingdefault}{\sfdefault}{bx}{n}

\usepackage{amsmath,amssymb,amsthm}
\newtheorem{proposition}{Proposition}
\usepackage{booktabs,graphicx}
\usepackage{subcaption}
\usepackage{algorithm,algpseudocode}
\usepackage{microtype}
\usepackage[round]{natbib}
\usepackage{authblk}
\usepackage{hyperref,url}
\newcommand{\doi}[1]{doi: {\urlstyle{rm}\href{https://doi.org/#1}{\nolinkurl{#1}}}}

\newcommand{\SL}{\textsc{Speculative Loop}}

\newcommand{\Readout}{\ensuremath{\mathrm{Readout}}}
\newcommand{\Init}{\ensuremath{\mathrm{Init}}}
\newcommand{\Blk}{\ensuremath{\mathrm{Block}}}
\newcommand{\Emb}{\ensuremath{\mathrm{Embed}}}
\newcommand{\targ}{\ensuremath{T}}

\newcommand{\spec}{k}

\title{Speculative Loop: An Empirical Analysis\\of Draft Depth for Loop Transformers}

\author[1]{Peihao Yang}
\author[1]{Bo Gao}
\author[2]{Teng Ma}
\author[1]{Tinghe Zhu}
\author[1]{Zheng Liu}
\author[1]{Tao Ma}
\affil[1]{Alibaba Cloud Computing, Hangzhou, China \\
  \texttt{\{yangpeihao.ph, qiongshi.gb, zhutinghe.th, wenqing.lz, boyu.mt\}@alibaba-inc.com}}
\affil[2]{Independent Researcher \\
  \texttt{stmatengss@gmail.com}}
  
\date{}

\begin{document}
\maketitle

\begin{abstract}
Loop Transformers reuse a shared block to increase computation per token, but every iteration lengthens autoregressive decoding. This report examines draft depth in native self-speculation: fewer loop iterations produce proposals, and standard full-depth verification preserves the target output distribution. We document this procedure in \SL{} and analyze its cost per emitted token. Joint loop depth and draft window examinations on Huginn show that additional draft iterations can retain longer prefixes while reducing throughput. Across three released checkpoints and four public benchmarks, mean vLLM speedups are $1.85\times$ on Huginn, $1.93\times$ on Parcae, and $1.83\times$ on Ouro using full-recomputation verification, with target depths from $4$ to $32$. We also evaluate a PyTorch implementation and give a sufficient condition for reusing draft states. On Huginn's HumanEval and MT-Bench workloads, the trained EAGLE-1 drafter is faster than native drafting at depth $8$, despite the native drafter retaining longer prefixes without additional parameters or training. The results characterize how draft depth, draft window size, and workload affect the cost of native drafting.
\end{abstract}

\section{Introduction}
\label{sec:intro}

Loop Transformers spend more computation per token by repeatedly applying a shared transformer block~\citep{huginn,ouro,parcae}. Weight sharing keeps the parameter count fixed as loop depth grows, but every iteration remains on the autoregressive critical path. Huginn-3.5B, for example, applies a four-layer block $32$ times: including its prelude and coda, each token requires $132$ layer passes. Reducing the number of iterations with early exit shortens this path by changing the prediction used to generate a token. We examine the cost of using shallow iterations for drafting while retaining the full-depth model as the target.

Speculative decoding amortizes a target pass over several output positions~\citep{specdec-leviathan,specdec-chen,blockwise}. In speculative sampling, a cheaper model proposes tokens sequentially, and the target checks them together. Its benefit depends on both the time spent drafting and the number of proposals retained. Learned drafters provide one way to balance these costs~\citep{eagle,eagle3}. A Loop Transformer provides another way by applying its own block fewer times produces a cheaper intermediate state. The checkpoint's existing coda and language-model head, which we call its native readout, turn that state into a proposal distribution. Draft computation can then be varied by changing depth, without training a new network or modifying the target.

This report analyzes draft depth in native self-speculation. Huginn and Ouro discuss using the loop for proposals and verification~\citep{huginn,ouro}. Parallel Samplers also evaluate shallow-depth self-speculation as a baseline~\citep{parallel-samplers}. But the thorough empicial analysis on this method itself is still missing. We use \SL{} to implement this decomposition with standard full-depth verification and measure how its configuration affects runtime. Our central question is: \emph{how many loop iterations should a drafter execute, given the cost of drafting and the proposals retained?}

Weight sharing alone does not answer that question. Every extra draft iteration is repeated at each proposed position, whereas its benefit comes from retaining a longer prefix during verification. On Huginn's HumanEval workload, doubling draft depth from $4$ to $8$ at a six-token window raises $\tau$ from $4.89$ to $6.03$, but lowers speedup from $2.302\times$ to $2.057\times$. A deeper draft is more predictive yet a worse use of decoding time. We express this trade-off as cost per emitted token and evaluate depth and window jointly. The decoder can also reuse draft states when the loop's cache dependencies permit continuation. Batched verification provides acceleration even with full recomputation.

The study covers three aspects:
\begin{itemize}
    \item \textbf{Cost analysis.} We relate draft depth and window size to work per emitted token. Huginn measurements show that retaining more proposals need not increase throughput, and that window choice depends on depth.
    \item \textbf{Implementation.} We specify native drafting, standard full-depth verification, and a sufficient condition for reusing intermediate states. Changing draft depth only alters the drafting loop, while the target model and its verification pass remain unmodified.
    \item \textbf{Empirical evaluation.} We measure three model families on four public benchmarks in PyTorch and vLLM, including batch-size scaling on Huginn. Mean vLLM speedups are $1.83$--$1.93\times$ with full recomputation. We also observe that on Huginn, trained EAGLE-1 outperforms native drafting at depth $8$ despite retaining shorter prefixes.
\end{itemize}

\section{Background and motivation}
\label{sec:background}

\paragraph{Loop Transformers.}
A Loop Transformer repeatedly applies a weight-shared block before predicting the next token. At input position $n$, write
\begin{align}
    e_n &= \Emb(x_n), \qquad s_n^{(0)}=\Init(e_n;\xi_n), \nonumber\\
    s_n^{(i)} &= \Blk(s_n^{(i-1)},e_n,\mathcal C_{<n},i),
        \quad i=1,\ldots,T, \label{eq:iterate}\\
    p_T(\cdot\mid x_{\le n})
        &=\operatorname{softmax}\!\left(\Readout(s_n^{(T)})\right). \nonumber
\end{align}
Here $\Emb$ includes the prelude, $\Readout$ comprises the coda and language-model head, and $\mathcal C_{<n}$ contains the attention cache of earlier positions. The block writes cache entries at each iteration, indexed by $i$ even though weights are shared. The $\xi_n$ denotes any randomness in state initialization. The target depth $T$ is fixed throughout decoding.

\paragraph{Speculative verification.}
Given a draft distribution $q$ and a target distribution $p$, speculative sampling accepts a proposed token $z\sim q$ with probability $\min\{1,p(z)/q(z)\}$. At the first rejection, it samples a replacement from $[p-q]_+/\sum_v[p(v)-q(v)]_+$ and discards the remaining proposals. The emitted tokens follow the target distribution~\citep{specdec-leviathan,specdec-chen}. Greedy verification instead retains the longest prefix matching the target's argmax and emits the target prediction at the first mismatch. Causal attention lets the target score the draft window in one forward pass. We use $k$ for the number of proposals and $\tau$ for the mean number of tokens emitted per round, including a correction or bonus when present.

\subsection{The opportunity in loop depth}
\label{sec:exp-premise}
\label{sec:exp-gap}

\begin{figure}[t]
\centering
\begin{subfigure}[t]{0.3233\textwidth}
\centering
\includegraphics[width=\linewidth]{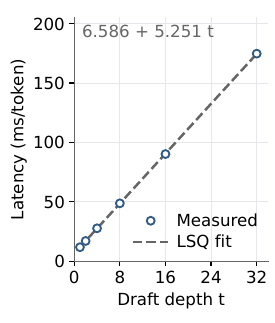}
\caption{Single-position cost and a least-squares fit over all six depths.}
\label{fig:results-latency}
\end{subfigure}\hfill
\begin{subfigure}[t]{0.3233\textwidth}
\centering
\includegraphics[width=\linewidth]{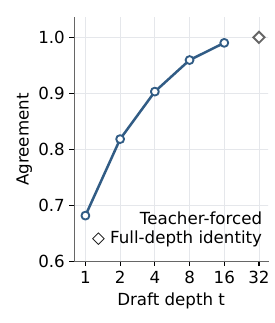}
\caption{Native-readout agreement on $7{,}168$ self-generated positions.}
\label{fig:results-agreement}
\end{subfigure}\hfill
\begin{subfigure}[t]{0.3233\textwidth}
\centering
\includegraphics[width=\linewidth]{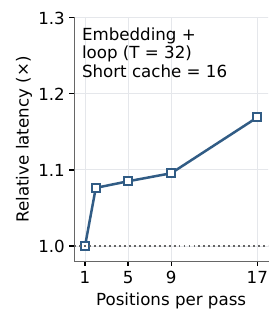}
\caption{Relative latency of a full-depth batch at cache length $16$, including the embedding and shared block but excluding the coda.}
\label{fig:results-batch}
\end{subfigure}
\caption{\textbf{The opportunity for shallow drafting and batched verification.} Huginn-3.5B on one L20. Appendix~\ref{app:raw} gives the measurement protocol.}
\label{fig:results}
\end{figure}

Huginn illustrates why fewer loop iterations can serve as a drafter (Figure~\ref{fig:results}). Single-position latency grows nearly linearly with depth (Figure~\ref{fig:results}\subref{fig:results-latency}): fitting all six measured depths gives $D(u)=6.59+5.25u$\,ms, with residuals below $0.4$\,ms. At $t=8$, the fitted cost is $27.8\%$ of a full $T=32$ step. On the model's own generated text, the native readout already agrees with the full-depth argmax at $90.30\%$ of positions after four iterations and $95.94\%$ after eight (Figure~\ref{fig:results}\subref{fig:results-agreement}). Much of the prediction is available before the full loop has run.

Verification can amortize the remaining expense across positions. In the short-cache measurement (Figure~\ref{fig:results}\subref{fig:results-batch}), processing nine positions together costs $1.096\times$ as much as one for the embedding and shared block. These measurements expose the opportunity: shallow readouts supply inexpensive proposals, and a full-depth batch checks several at once. The end-to-end benefit then depends on how many proposals survive when the shallow model conditions on its own drafts, which we measure in \S\ref{sec:experiments}.

\section{Decoding implementation}
\label{sec:method}

\begin{figure}[t]
\centering
\includegraphics[width=\textwidth]{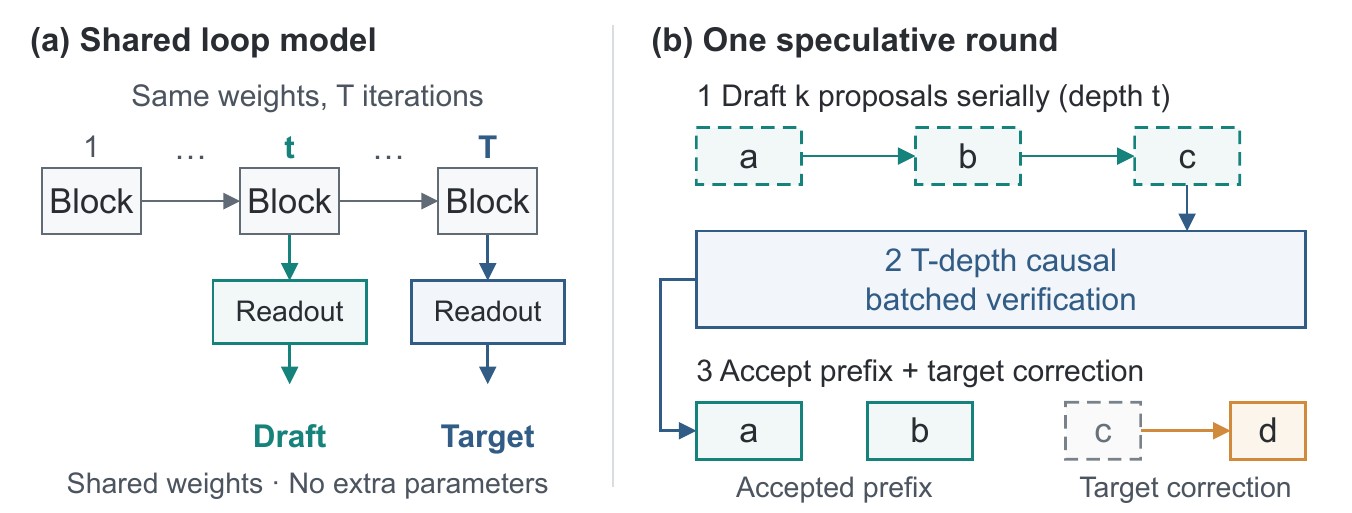}
\caption{\textbf{Self-speculation along loop depth.} (a) The native readout maps states after $t$ or $T$ applications of the same block to token predictions. (b) Shallow passes propose tokens sequentially. A full-depth causal batch verifies them. The decoder retains the accepted prefix and replaces the first rejected proposal with a target correction.}
\label{fig:method}
\end{figure}

\SL{} is the native self-speculation implementation used in this study. A round drafts $k$ tokens at depth $t<T$ and verifies them at the fixed target depth $T$ (Figure~\ref{fig:method}). Both computations use the same checkpoint and native readout. This section specifies the decoding procedure, its cost model, and the conditions for reusing draft computation.

\subsection{Native drafting and full-depth verification}
\label{sec:method-draft}
\label{sec:method-verify}

Let $x_n$ be the last emitted token. Starting from the verified prefix, the drafter processes $x_n$ and then its own proposals for $k$ steps. Each step computes the next-token distribution
\begin{equation}
    q_{n+j+1}(\cdot)
    =\operatorname{softmax}\!\left(\Readout(s_{n+j}^{(t)})\right),
    \qquad j=0,\ldots,k-1,
    \label{eq:draft}
\end{equation}
and samples $\tilde x_{n+j+1}\sim q_{n+j+1}$, or takes its argmax for greedy decoding. Each proposal becomes the input to the next shallow pass.

Our vLLM implementation uses full recomputation: the verifier processes the $k+1$ inputs $x_n,\tilde x_{n+1},\ldots,\tilde x_{n+k}$ together at full depth. The first $k$ positions supply target conditionals for the proposals; the last position supplies a bonus token if all proposals are accepted. Applying the rule in \S\ref{sec:background} retains a prefix of length
\begin{equation}
    m=\max\{r\in\{0,\ldots,k\}:\text{proposals }1,\ldots,r
        \text{ are accepted}\}.
    \label{eq:prefix}
\end{equation}
Let $R$ denote the number of tokens emitted in a round. The round emits these $m$ accepted tokens and a target correction if $m<k$, or a bonus if $m=k$, so $R=m+1$. The cache retains only the verified input prefix. The final emitted token becomes the next uncached input. Standard speculative verification preserves the target distribution for any fixed draft depth and window.

\subsection{Depth and window determine cost per emitted token}
\label{sec:method-cost}

Increasing $t$ spends more work on every proposal. Increasing $k$ adds proposals whose prefixes may not survive. Both choices must repay their cost through more tokens per verification round. Let $D(u)=a+bu$ approximate one-position latency at depth $u$, $V(t,k)$ the verification cost, and $H$ the remaining per-round overhead. The round cost, time per emitted token, and approximate speedup are
\begin{equation}
    C(t,k)=kD(t)+V(t,k)+H,\qquad
    L(t,k)=\frac{C(t,k)}{\tau(t,k)},\qquad
    S(t,k)\approx\frac{D(T)}{L(t,k)}.
    \label{eq:speedup}
\end{equation}
Full recomputation includes a $k+1$-position target pass in $V$. The intercept $a$ accounts for work outside the loop, including the prelude and readout. Since $a>0$, the relative draft cost $(a+bt)/(a+bT)$ exceeds the depth ratio $t/T$. Even a very shallow draft must pay this fixed work at every proposed position.

For prefix survival $Q_j=\Pr(m\ge j)$, the expected output of bonus verification is, away from termination boundaries,
\begin{equation}
    \tau=1+\sum_{j=1}^{k}Q_j,\qquad
    Q_j=\prod_{\ell=1}^{j}\Pr(m\ge\ell\mid m\ge\ell-1).
    \label{eq:alpha}
\end{equation}
Later proposals contribute only when the entire preceding prefix is accepted. This is why increasing the window has diminishing returns even with constant conditional acceptance.

A configuration change adding cost $\Delta C$ and expected output $\Delta\tau>0$ reduces $L$ exactly when
\begin{equation}
    \frac{\Delta C}{\Delta\tau}<\frac{C}{\tau}.
    \label{eq:marginal}
\end{equation}
Extending the bonus window from $k$ to $k+1$ adds expected output $Q_{k+1}$, at the cost of another draft step and any increase in verification. Increasing depth can improve survival throughout the window, but repeats the additional iterations at all $k$ draft steps. We use this accounting to interpret throughput over measured $(t,k)$ pairs, rather than selecting configurations by acceptance alone.

\subsection{Reusing the draft computation}
\label{sec:method-correctness}

Verification can reuse draft states if their computation is a prefix of the full target pass, including its attention dependencies.

\begin{proposition}[Reusable loop prefix]
\label{prop:prefix}
Suppose the initialization and first $t$ updates are independent of the chosen stopping depth. Suppose also that an update at iteration $i$ reads only cache entries of earlier positions produced by iteration $i$ or earlier. With shared initial states and the target's causal attention, shallow drafting computes the same depth-$t$ states as the full model on the proposed input prefix.
\end{proposition}

Continuation runs iterations $t+1$ through $T$ and applies the native readout, sharing any random initialization by position. The $k$ draft steps save shallow states for inputs at positions $n,\ldots,n+k-1$, but not for the final proposal $\tilde x_{n+k}$. A bonus would require an additional shallow pass on that proposal before continuing a $k+1$-position batch. Our Huginn and Parcae PyTorch implementations instead continue only the $k$ saved inputs, without a bonus. This is an implementation choice, not a requirement of \SL{}. A round then emits $m+1$ tokens if $m<k$, or $k$ if $m=k$, giving $R=\min(m+1,k)$ and $\tau=\mathbb E[R]=1+\sum_{j=1}^{k-1}Q_j$. Appendix~\ref{app:algorithm} gives the proof, cache boundaries, and continuation algorithm.

\section{Evaluation}
\label{sec:experiments}

The evaluation measures native drafting across released checkpoints, then examines depth--window choices, trained-drafter comparisons, and batch-size scaling on Huginn. We report both throughput and acceptance to distinguish predictive benefit from computational cost.

\paragraph{Setup.}
We evaluate Huginn-3.5B ($T=32$), Parcae-1.3B ($T=8$), and Ouro-1.4B ($T=4$)~\citep{huginn,parcae,ouro} on a single NVIDIA L20 (46\,GB), using bf16 and greedy decoding. The workloads cover dialogue (MT-Bench, all $80$ first-turn prompts), code generation (HumanEval), mathematical reasoning (GSM8K), and instruction response (Alpaca), with $100$ prompts from each of the latter three. Generation uses the checkpoint's chat template where available and a $256$-token budget. We implement \SL{} in vLLM~0.25.1~\citep{vllm} and in a PyTorch harness, each with a same-stack autoregressive baseline. The cross-model evaluation holds one draft configuration fixed per model. The Huginn study examines both depth and window. Appendix~\ref{app:impl} specifies configuration selection and stopping rules.

\paragraph{Metrics.}
We report throughput speedup over autoregressive decoding, time per output token (TPOT), and mean acceptance length $\tau$, including the target correction or bonus. The cross-model vLLM table averages per-prompt speedups within each benchmark, then weights the four benchmarks equally. The Huginn drafter and batch-size comparisons use pooled workload throughput. vLLM timing includes prompt processing; PyTorch timing measures decoding. Counter and aggregation definitions appear in Appendix~\ref{app:impl}.

\subsection{Acceleration across model families}
\label{sec:exp-e2e}
\label{sec:exp-vllm}

\begin{table}[t]
\centering
\small
\setlength{\tabcolsep}{4pt}
\begin{tabular}{lcrrrrr}
\toprule
Model & $t,k$ & MT-Bench & HumanEval & GSM8K & Alpaca & Mean \\
\midrule
Huginn-3.5B & $8,6$ & 1.828 & 2.014 & 1.892 & 1.683 & 1.854 \\
Parcae-1.3B & $1,8$ & 1.723 & 2.141 & 1.834 & 2.020 & 1.929 \\
Ouro-1.4B & $1,4$ & 1.540 & 2.267 & 2.006 & 1.507 & 1.830 \\
\bottomrule
\end{tabular}

\caption{\textbf{End-to-end speedup in vLLM.} One L20, batch one, greedy, bf16, eager execution. Each row uses one fixed draft configuration. Mean is the equal-weight average of the four benchmark means. Verification recomputes the full loop and includes a bonus position.}
\label{tab:vllm}
\end{table}

At the fixed configurations in Table~\ref{tab:vllm}, \SL{} has measured speedups above one for all three checkpoints on every benchmark. Mean speedups are $1.854\times$ on Huginn, $1.929\times$ on Parcae, and $1.830\times$ on Ouro. The benefit spans target depths from four to $32$ iterations. HumanEval gives the largest gain for each model, reaching $2.267\times$ on Ouro. All of these results use full recomputation: shallow drafting and batched verification provide the gain without state reuse.

The PyTorch implementation also accelerates all three checkpoints (Appendix~\ref{app:pytorch}). Table~\ref{tab:tpot} puts these gains in absolute terms: Huginn's mean decoding TPOT falls from $166.0$ to $85.1$\,ms, while Parcae and Ouro save $24.9$ and $18.2$\,ms per token. The two implementations use windows selected within their respective stacks.

\begin{table}[t]
\centering
\small
\setlength{\tabcolsep}{3.5pt}
\begin{tabular}{lcccccc}
\toprule
Model & $\targ$ & $t,k$ & AR TPOT & \SL{} TPOT & saved/token & $\tau$ \\
\midrule
Huginn-3.5B & 32 & $8,8$ & 166.0 ms & 85.1 ms & 80.8 ms & 5.87 \\
Parcae-1.3B & 8 & $1,12$ & 55.3 ms & 30.3 ms & 24.9 ms & 8.94 \\
Ouro-1.4B & 4 & $1,6$ & 46.2 ms & 28.0 ms & 18.2 ms & 4.42 \\
\bottomrule
\end{tabular}

\caption{\textbf{Absolute decoding latency in the PyTorch harness.} One L20, bf16, batch one, three seeds. AR denotes autoregressive decoding. TPOT is pooled per run and averaged with prompt-count weights; $\tau$ is averaged over prompt--seed pairs. Savings are rounded after subtraction. Huginn and Parcae use continuation; Ouro uses recomputation.}
\label{tab:tpot}
\end{table}

\subsection{Selecting depth and window together}

\begin{figure}[t]
\centering
\begin{subfigure}[t]{0.4056\textwidth}
\centering
\includegraphics[width=\linewidth]{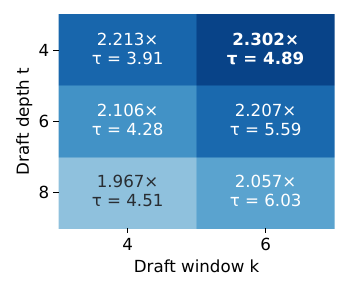}
\caption{HumanEval}
\label{fig:configuration-humaneval}
\end{subfigure}\hfill
\begin{subfigure}[t]{0.4056\textwidth}
\centering
\includegraphics[width=\linewidth]{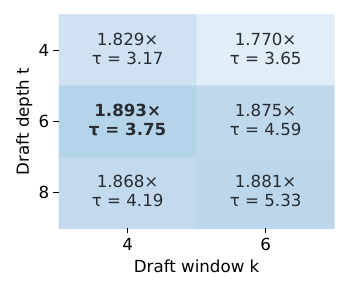}
\caption{MT-Bench}
\label{fig:configuration-mtbench}
\end{subfigure}\hfill
\begin{minipage}[t]{0.1587\textwidth}
\centering
\includegraphics[width=\linewidth]{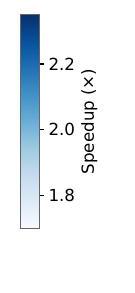}
\end{minipage}
\caption{\textbf{Depth and window jointly determine throughput.} Huginn in vLLM with batch size one. Each cell shows speedup and $\tau$, and bold marks the best measured speedup per dataset. All configurations use the same full-depth baseline within each dataset.}
\label{fig:configuration}
\end{figure}

\paragraph{Higher acceptance does not ensure higher throughput.}
Figure~\ref{fig:configuration} compares $t\in\{4,6,8\}$ and $k\in\{4,6\}$ on Huginn. Increasing depth raises $\tau$ at both windows on both workloads. Throughput follows a different pattern: on HumanEval (Figure~\ref{fig:configuration}\subref{fig:configuration-humaneval}), it falls at every depth increase. At $k=6$, moving from $t=4$ to $t=8$ raises $\tau$ from $4.89$ to $6.03$ but lowers speedup from $2.302\times$ to $2.057\times$. The extra accepted tokens do not repay the additional loop iterations at all six draft steps. MT-Bench (Figure~\ref{fig:configuration}\subref{fig:configuration-mtbench}) instead reaches its largest measured speedup at $t=6,k=4$.

\paragraph{The preferred window depends on depth.}
On MT-Bench, widening from $k=4$ to $k=6$ reduces measured throughput at $t=4$, but increases it at $t=8$. The gain in $\tau$ from a longer window must cover its extra draft steps, whose cost also depends on depth. We therefore compare depth and window as a pair rather than selecting them independently. The PyTorch experiments also show workload dependence: at Parcae $t=1$, extending beyond $k=8$ helps HumanEval and hurts MT-Bench (Appendix~\ref{app:sweep}).

\subsection{Comparison with trained drafters}
\label{sec:exp-eagle}

We compare \SL{} with target-specific EAGLE-1 and EAGLE-3 drafters trained for Huginn with their official trainers and the same $9{,}000$-conversation corpus. EAGLE-1 has $451$\,M draft parameters and shares the target output head; EAGLE-3 has $732$\,M parameters including its own head. All methods use single-chain drafting with the same full-depth verifier in vLLM. Table~\ref{tab:eagle} reports the best measured window on each workload, fixing \SL{} at $t=8$. EAGLE-1 and EAGLE-3 completed $161$ and $40$ training passes, respectively. Appendix~\ref{app:impl} gives the training settings and timing protocol.

\begin{table}[t]
\centering
\small
\setlength{\tabcolsep}{7pt}
\begin{tabular}{lcc}
\toprule
drafter & HumanEval & MT-Bench \\
\midrule
EAGLE-1 & 3.04/2.485 {\scriptsize($\spec{=}7$)} & 2.51/2.122 {\scriptsize($\spec{=}6$)} \\
EAGLE-3 & 2.24/1.917 {\scriptsize($\spec{=}6$)} & 1.95/1.726 {\scriptsize($\spec{=}4$)} \\
\SL{} ($t=8$) & 6.73/2.052 {\scriptsize($\spec{=}7$)} & 5.33/1.884 {\scriptsize($\spec{=}6$)} \\
\bottomrule
\end{tabular}

\caption{\textbf{Training-free and trained drafting on Huginn.} Each cell reports $\tau$/speedup at the best measured $k\in\{4,6,7\}$. \SL{} fixes $t=8$. Speedup divides workload throughput by the pooled throughput of autoregressive runs before and after each method's tests. First repetition, $100$ HumanEval or $80$ MT-Bench requests, one L20, batch one, greedy, bf16. Bold identifies the highest measured speedup.}
\label{tab:eagle}
\end{table}

At $t=8$, \SL{} retains longer prefixes but is slower than trained EAGLE-1 on both workloads. On HumanEval, their best-window speedups are $2.052\times$ and $2.485\times$, with $\tau=6.73$ and $3.04$. On MT-Bench, they reach $1.884\times$ and $2.122\times$, with $\tau=5.33$ and $2.51$. EAGLE-3 reaches $1.917\times$ and $1.726\times$. Native drafting spends more computation on each proposal. Its longer retained prefixes do not offset that cost relative to EAGLE-1 at this depth.
\begin{figure}[t]
\centering
\includegraphics[width=0.97\textwidth]{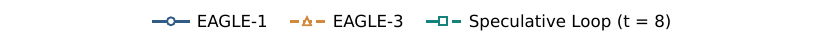}

\vspace{2pt}
\begin{subfigure}[t]{0.485\textwidth}
\centering
\includegraphics[width=\linewidth]{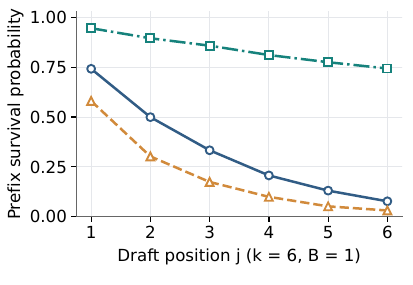}
\caption{HumanEval}
\label{fig:drafters-survival-humaneval}
\end{subfigure}\hfill
\begin{subfigure}[t]{0.485\textwidth}
\centering
\includegraphics[width=\linewidth]{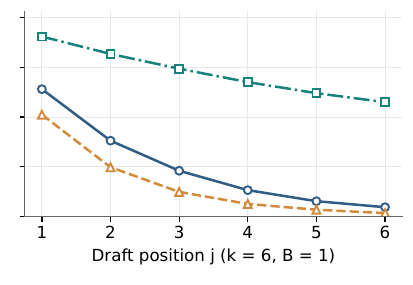}
\caption{MT-Bench}
\label{fig:drafters-survival-mtbench}
\end{subfigure}

\vspace{2pt}
\begin{subfigure}[t]{0.485\textwidth}
\centering
\includegraphics[width=\linewidth]{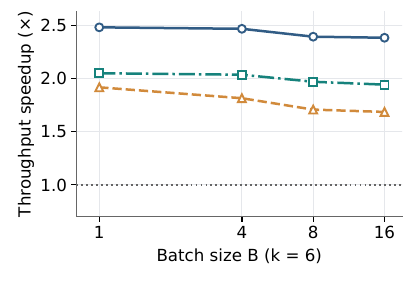}
\caption{HumanEval}
\label{fig:drafters-batch-humaneval}
\end{subfigure}\hfill
\begin{subfigure}[t]{0.485\textwidth}
\centering
\includegraphics[width=\linewidth]{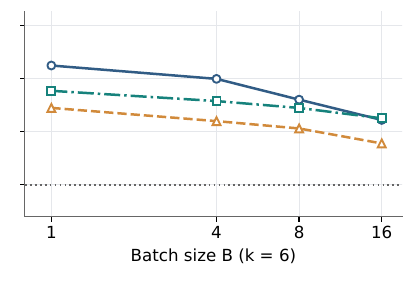}
\caption{MT-Bench}
\label{fig:drafters-batch-mtbench}
\end{subfigure}
\caption{\textbf{Prefix survival and batch-size scaling on Huginn.} Top: prefix survival; bottom: batch-size scaling with the same trained drafters ($161$/$40$ passes). HumanEval ($100$ requests), MT-Bench ($80$), $k=6$, \SL{} at $t=8$, one L20 in vLLM. Each point is one full-workload run; $B=1$ uses the first repetition.}
\label{fig:drafters}
\end{figure}

Figure~\ref{fig:drafters} fixes $k=6$ for all methods and $t=8$ for \SL{}. At $B=1$ on HumanEval/MT-Bench, accepted proposals as a fraction of all drafted tokens are $83.8\%$/$72.2\%$ for \SL{}, $33.1\%$/$25.1\%$ for EAGLE-1, and $20.6\%$/$16.7\%$ for EAGLE-3. The sixth proposal survives in $74.3\%$/$57.4\%$ of rounds with \SL{}, $7.7\%$/$4.7\%$ with EAGLE-1, and $3.1\%$/$1.7\%$ with EAGLE-3 (Figure~\ref{fig:drafters}\subref{fig:drafters-survival-humaneval} and~\subref{fig:drafters-survival-mtbench}). These curves show acceptance across a shared window; Table~\ref{tab:eagle} separately compares throughput-selected configurations.

\subsection{Batch-size scaling}
\label{sec:exp-cost}

The trained drafters retain a throughput gain as request batches grow (Figure~\ref{fig:drafters}\subref{fig:drafters-batch-humaneval} and~\subref{fig:drafters-batch-mtbench}). Each point processes the complete workload in chunks of at most $B$ requests, normalized by the baseline at the same batch size. From $B=1$ to $16$, \SL{} speedup decreases from $2.050\times$ to $1.942\times$ on HumanEval and from $1.884\times$ to $1.625\times$ on MT-Bench. The benefit narrows but remains above autoregressive decoding over the measured range.

EAGLE-1 is faster than fixed-depth \SL{} at every measured batch size on HumanEval. On MT-Bench it is faster at $B=1,4,8$; at $B=16$ they are close, with speedups of $1.610\times$ and $1.625\times$, respectively. Together with the depth examinations, these results show why a draft configuration must be evaluated at the intended workload and batch size, rather than chosen by acceptance alone.

\section{Related work}
\label{sec:related}

\paragraph{Speculative decoding.}
Blockwise decoding and speculative sampling reduce sequential target calls by verifying several proposals together~\citep{blockwise,specdec-leviathan,specdec-chen}. EAGLE uses target features for drafting~\citep{eagle}. EAGLE-2 adapts the draft tree~\citep{eagle2}, and EAGLE-3 combines multi-layer features with training-time rollouts~\citep{eagle3}. Medusa adds prediction heads~\citep{medusa}, while Lookahead builds proposals through parallel token updates~\citep{lookahead}. DFlash generates proposals with a block-diffusion drafter~\citep{dflash}. DSpark combines semi-autoregressive drafting with confidence-scheduled verification~\citep{dspark}. Some methods also trade proposal cost against acceptance~\citep{distillspec,online-specdec}. \SL{} uses the standard speculation and verification principle, with loop depth controlling the cost of a draft supplied by the target itself.

\paragraph{Self-speculation and nested models.}
Draft~\&~Verify skips selected transformer layers without additional training~\citep{draftverify}. LayerSkip trains intermediate exits and reuses prefix-layer computation during verification~\citep{layerskip}. Matryoshka language-model suites and MFS jointly train nested sub-models that share parameters and can draft for larger members~\citep{matryoshka-lm,mfs}. These methods obtain smaller drafters by changing which layers or parameters execute. \SL{} varies the number of applications of the shared block. The evaluated checkpoints already expose a useful native readout at shallow depths, so neither the drafter nor the target requires additional training.

\paragraph{Loop-Transformer inference.}
ALBERT shares parameters across layers~\citep{albert}, while looped architectures repeatedly apply shared blocks~\citep{universal-transformer,giannou-looped,huginn,ouro,parcae}. Adaptive-depth models select exits~\citep{adaptive-depth-looped}. Continuous Depth Batching schedules them without changing the adaptive model's predictions or exit decisions~\citep{cdb}. \citet{parallel-samplers} overlap token generation with latent refinement and also evaluate shallow-depth self-speculation as a baseline (their Table~1). Their diffusion-forcing sampler freezes candidate tokens using a convergence threshold. \SL{} uses standard speculative verification against a fixed full-depth target. This report builds on the native proposal--verification decomposition discussed in Huginn and Ouro~\citep{huginn,ouro}, examining implementation across checkpoints and joint depth--window trade-offs on Huginn. We also implement \SL{} in vLLM serving engine to evaluate the real-world performance in batching.

\section{Discussion and limitations}
\label{sec:limitations}

Loop depth provides a draft-cost parameter without changing the target checkpoint. The useful range depends on the native readout at shallow depths and on the cost of batching full-depth verification. A checkpoint with weak shallow predictions needs more draft computation or a separately trained drafter. Our evaluation uses fixed depth, window and batch size configurations.

Draft depth can also vary by token while the target depth remains fixed. An adaptive drafter could use prediction uncertainty and recent verification outcomes to estimate token difficulty and draft accuracy, stopping earlier on easier tokens and allocating more iterations to harder ones. Designing such a policy and evaluating whether its savings outweigh the decision overhead remain future work.

The measurements cover three model families on one GPU type, with greedy performance results and submitted batches of up to $16$ requests. Sampling is implemented in the PyTorch harness. Its performance, long-context generation, and tensor-parallel serving remain to be evaluated. 

\section{Conclusion}
\label{sec:conclusion}

This report analyzes draft depth through \SL{} measurements across three model families and two inference stacks. Mean vLLM speedups are $1.83$--$1.93\times$ with full-recomputation verification. On Huginn, more draft iterations retain longer prefixes but can reduce throughput, and the preferred window depends on depth. These observations support comparing depth and window jointly for the intended workload, using work per emitted token rather than acceptance alone.

\label{bodyend}

\clearpage
\section*{Reproducibility Statement}

The experiments use publicly released checkpoints and their modeling code. Section~\ref{sec:experiments} specifies the hardware, target depth, decoding settings, and metrics. Appendix~\ref{app:impl} details the prompts, training settings, timing, and aggregation; Appendix~\ref{app:algorithm} gives the continuation algorithm. The data figures are generated from the experiment artifacts, and the mechanism diagram has an editable draw.io source. We will release the measurement and evaluation scripts as supplementary material.

\section*{Ethics Statement}

This work studies inference acceleration for publicly released language models and involves no human-subject experiments. Verification is intended to retain the target model's decoding behavior, including its existing capabilities and limitations. Faster inference can lower the cost of both beneficial and harmful uses of those models.

\section*{AI Use Statement}

Generative AI tools assisted with code implementation. They also assisted with manuscript drafting and editing and figure generation. The authors are responsible for verifying the measurements and artifacts, including material developed with AI assistance.

\bibliographystyle{plainnat}
\bibliography{references}

\clearpage
\appendix
\section{Evaluation protocol}
\label{app:impl}

\paragraph{Checkpoints and configurations.}
\sloppypar
We use \path{tomg-group-umd/huginn-0125}, \path{SandyResearch/parcae-1.3b}, and \path{ByteDance/Ouro-1.4B}, with target depths $32$, $8$, and $4$. Their $(t,k)$ settings are $(8,8)$, $(1,12)$, and $(1,6)$ in PyTorch, and $(8,6)$, $(1,8)$, and $(1,4)$ in vLLM. The vLLM windows maximize mean prompt-level speedup on a pilot of $20$ HumanEval and $20$ MT-Bench prompts, drawn from the final workloads. Candidate windows are $\{2,4,6,8,12\}$, $\{4,8,12,16\}$, and $\{2,3,4,6\}$, respectively. The selected window is then fixed across all four benchmarks. Table~\ref{tab:eagle} uses the first full-workload repetition, selecting $k\in\{4,6,7\}$ per method with \SL{} at $t=8$. Figure~\ref{fig:configuration} varies $t\in\{4,6,8\}$ and $k\in\{4,6\}$.

\paragraph{Prompts and termination.}
Prompts are whitespace-normalized and use Huginn's or Ouro's chat template. Parcae uses raw prompts. Prefill runs at full depth. PyTorch uses seeds $1234$, $2345$, and $3456$. Stochastic initialization at position $n$ uses $\mathrm{seed}_0+n$ in both cases. Stop-token sets are $\{65505,65508,65511\}$, $\{1\}$, and $\{0,2\}$ for Huginn, Parcae, and Ouro. PyTorch checks the $256$-token budget at round boundaries, allowing a final-round overshoot, and truncates at the first stop token. vLLM enforces its generation limit and configured stop tokens. Each comparison uses the same stopping rules in both cases.

\paragraph{Timing and aggregation.}
vLLM timing includes prompt processing and excludes model loading. PyTorch times decoding after warmup and synchronizes CUDA around timing, excluding prefill and its first output token. Tables~\ref{tab:vllm}, \ref{tab:e2e}, and~\ref{tab:sweep} use per-prompt throughput ratios over autoregressive decoding. Table~\ref{tab:vllm} weights its four benchmark means equally. Table~\ref{tab:tpot} averages per-run TPOT (total decoding time/total output tokens) with prompt-count weights. Table~\ref{tab:e2e} reports mean and sample standard deviation over prompt--seed pairs. 
Table~\ref{tab:eagle} and Figures~\ref{fig:configuration} and~\ref{fig:drafters} use total returned tokens/total generate-call time, normalized by baseline throughput rather than averaging per-prompt ratios. 

Runs use separate processes, serial execution, and no asynchronous scheduling. Three repetitions on $20$ prompts per benchmark give mean-speedup relative standard deviations of $2.9\%$ (Parcae) and $3.8\%$ (Ouro).

\paragraph{Acceptance.}
PyTorch averages emitted tokens per round over prompt--seed pairs. vLLM uses $\tau=1+A/R$ for accepted proposals $A$ and rounds $R$. Its correction or bonus slot may be suppressed at termination. Proposal acceptance is $A/(kR)$. Prefix survival at position $j$ counts rounds accepting the first $j$ proposals, divided by $R$.

\paragraph{EAGLE training.}
The trained drafters use $8{,}550$ training and $450$ validation conversations, assistant-span supervision, and peak learning rate $5\times10^{-5}$. EAGLE-1 completed $161$ training passes; EAGLE-3 completed $40$. They share data but differ in optimization budget (Table~\ref{tab:training}). EAGLE-1 shares the target head. EAGLE-3 learns a $169$\,M-parameter head with a frequency-selected vocabulary and uses three auxiliary loop states.

\begin{table}[H]
\centering
\small
\begin{tabular}{lrr}
\toprule
Setting & EAGLE-1 & EAGLE-3 \\
\midrule
Draft vocabulary & $65{,}536$ & $32{,}000$ \\
Effective batch & $8$ & $56$ \\
Warmup / schedule steps & $2{,}000/800{,}000$ & $271/6{,}108$ \\
\bottomrule
\end{tabular}
\caption{Target-specific drafter training settings for Huginn.}
\label{tab:training}
\end{table}

\begin{figure}[H]
\centering
\includegraphics[width=\textwidth]{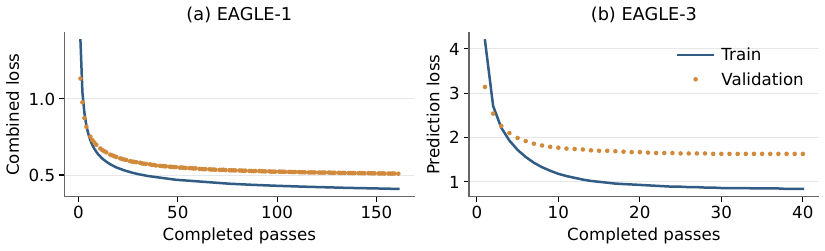}
\caption{\textbf{Training and validation loss during Huginn drafter training.} Validation dots show only recorded observations. EAGLE-1 reports its combined regression and prediction loss; EAGLE-3 reports prediction loss at the first draft position. Loss magnitudes are not comparable across panels.}
\label{fig:eagle-training-loss}
\end{figure}

\paragraph{Training loss.}
Figure~\ref{fig:eagle-training-loss} shows the H20 training runs whose final checkpoints are evaluated in Table~\ref{tab:eagle} and Figure~\ref{fig:drafters}. EAGLE-1 completed $161$ training passes, ending at train and validation losses of $0.4095$ and $0.5092$. EAGLE-3 completed $40$ passes, ending at first-position prediction losses of $0.84$ and $1.63$.

\section{Supplementary results}
\label{app:pytorch}

\begin{table}[H]
\centering
\small
\setlength{\tabcolsep}{3pt}
\resizebox{\textwidth}{!}{
\begin{tabular}{lcccccc}
\toprule
Model & $t,k$ & MT-Bench & HumanEval & GSM8K & Alpaca & Avg \\
\midrule
Huginn-3.5B ($\tau$=5.87) & $8,8$ & $1.866 \pm 0.349\times$ & $2.119 \pm 0.254\times$ & $1.911 \pm 0.288\times$ & $1.761 \pm 0.415\times$ & $\mathbf{1.917 \pm 0.357}$ \\
Parcae-1.3B ($\tau$=8.94) & $1,12$ & $1.805 \pm 0.450\times$ & $2.184 \pm 0.406\times$ & $1.845 \pm 0.344\times$ & $1.875 \pm 0.412\times$ & $\mathbf{1.934 \pm 0.429}$ \\
Ouro-1.4B ($\tau$=4.42) & $1,6$ & $1.349 \pm 0.326\times$ & $2.033 \pm 0.136\times$ & $1.894 \pm 0.230\times$ & $1.492 \pm 0.325\times$ & $\mathbf{1.710 \pm 0.381}$ \\
\bottomrule
\end{tabular}
}
\caption{\textbf{PyTorch speedup by benchmark.} One L20, bf16, greedy, batch one, three seeds. Entries are mean $\pm$ sample standard deviation across prompt--seed pairs. Huginn and Parcae use continuation. Ouro uses recomputation. $\tau$ averages emitted tokens per round over prompts. These $36$ runs also supply the absolute latencies in Table~\ref{tab:tpot}.}
\label{tab:e2e}
\end{table}

\paragraph{Window selection.}
\label{app:sweep}
Table~\ref{tab:sweep} varies the PyTorch window at fixed draft depth. Parcae illustrates the workload dependence: beyond $k=8$, speedup rises on HumanEval and falls on MT-Bench. The cross-model evaluation fixes one window per model across workloads.
\begin{table}[H]
\centering
\small
\setlength{\tabcolsep}{4pt}
\begin{tabular}{llrrrrrr}
\toprule
Model & Dataset & $k=2$ & $4$ & $6$ & $8$ & $12$ & $16$ \\
\midrule
Huginn ($t=8$) & HumanEval & $1.420$ & $1.894$ & $2.062$ & $\mathbf{2.159}$ & $2.143$ & --- \\
 & MT-Bench & $1.361$ & $1.697$ & $\mathbf{1.732}$ & $1.705$ & $1.547$ & --- \\
Parcae ($t=1$) & HumanEval & $1.280$ & $1.823$ & --- & $2.180$ & $2.314$ & $\mathbf{2.405}$ \\
 & MT-Bench & $1.238$ & $1.598$ & --- & $\mathbf{1.728}$ & $1.677$ & $1.568$ \\
Ouro ($t=1$) & HumanEval & $1.254$ & $1.762$ & $\mathbf{1.991}$ & --- & --- & --- \\
 & MT-Bench & $1.112$ & $\mathbf{1.273}$ & $1.211$ & --- & --- & --- \\
\bottomrule
\end{tabular}
\caption{\textbf{PyTorch window configurations.} Speedup on $25$ prompts per benchmark, one L20, bf16, greedy, batch one. Bold marks the largest measured value. Dashes denote unmeasured configurations.}
\label{tab:sweep}
\end{table}

\paragraph{Probe protocol.}
\label{app:raw}
Figure~\ref{fig:results}(a) times the full Huginn model with a nominal $256$-token budget and fits all six depths. Figure~\ref{fig:results} (b) reads intermediate states on $7{,}168$ teacher-forced, self-generated positions with shared initialization. At $t=8$, agreement is $0.9594$ on this text and $0.8832$ on a separate external corpus. Figure~\ref{fig:results} (c) reports median embedding-plus-loop latency at cache length $16$, excluding the coda. These probes characterize the readout and batch cost. The decoding experiments measure acceptance on generated drafts.

\section{Loop continuation}
\label{app:algorithm}
\label{app:limits}

\paragraph{Proof of Proposition~\ref{prop:prefix}.}
\label{app:prefix-proof}
Proceed in causal position order, the first input reads only the verified cache, so its first $t$ updates match the target's. At each later input, the required cache entries of earlier positions match by induction. Deeper updates are not read. Shared initialization then gives matching states through depth $t$. This holds on the proposed input prefix, including the input whose prediction is used for the first rejected proposal.

Algorithm~\ref{alg:sl} uses $k$ verification positions without a bonus. Sampling substitutes the rejection rule in \S\ref{sec:background} for argmax comparison. Cache boundaries are unchanged. Termination checks are omitted.

\begin{algorithm}[H]
\caption{Speculative Loop with continuation: one greedy round}
\label{alg:sl}
\small
\begin{algorithmic}[1]
\Require model $(\Emb,\Init,\Blk,\Readout)$; depths $t<T$; window $k$
\Require verified cache $\mathcal C_{<n}$; last emitted token $x_n$; shared draws $\xi$
\For{$j=0,\ldots,k-1$}
    \State $e_j\gets\Emb(x_{n+j})$; $s_j\gets\Init(e_j;\xi_{n+j})$
    \State run iterations $1,\ldots,t$ at position $n+j$, storing $e_j,s_j$ and cache entries
    \State $\tilde x_{n+j+1}\gets\arg\max\Readout(s_j)$; $x_{n+j+1}\gets\tilde x_{n+j+1}$
\EndFor
\State batch stored states at input positions $n,\ldots,n+k-1$
\State discard draft-only exit-cache entries
\State run iterations $t+1,\ldots,T$ on the batch with target causal attention
\State $\hat x_{n+j+1}\gets\arg\max\Readout(s_j)$ for each batch position $j$
\State $m\gets$ length of the matching proposal prefix
\If{$m<k$}
    \State $y\gets(\tilde x_{n+1},\ldots,\tilde x_{n+m},\hat x_{n+m+1})$
    \State remove cache entries after input position $n+m$ at every layer pass
\Else
    \State $y\gets(\tilde x_{n+1},\ldots,\tilde x_{n+k})$
\EndIf
\State \Return $y$, cache through $n+|y|-1$, next input position $n+|y|$
\end{algorithmic}
\end{algorithm}

\paragraph{Cache dependencies and the bonus position.}
Huginn resumes stored prelude outputs and depth-$t$ states at their original iteration indices. Parcae passes fixed $T$ to the block in both paths. The iteration $i$ uses core-cache base $n_{\rm pre}+(i-1)n_{\rm core}$ and the coda uses $n_{\rm pre}+Tn_{\rm core}$. Draft coda entries are cleared before verification. Ouro uses full recomputation with an explicit causal mask. Extending continuation to a $k+1$-position bonus batch requires an additional shallow pass on the final proposal $\tilde x_{n+k}$: drafting predicts this token but does not compute its input state. Full recomputation processes this extra input directly at depth $T$. 
\end{document}